\documentclass{article}

\PassOptionsToPackage{numbers, compress}{natbib}

\usepackage[main,final]{neurips_2026}

\usepackage[utf8]{inputenc} 
\usepackage[T1]{fontenc}    
\usepackage{hyperref}       
\usepackage{url}            
\usepackage{booktabs}       
\usepackage{amsfonts}       
\usepackage{nicefrac}       
\usepackage{microtype}      
\usepackage{xcolor}         
\usepackage{graphicx}       
\usepackage{amsmath}        
\usepackage{amsthm}         
\usepackage{amssymb}        
\usepackage{dsfont}         

\usepackage{xspace}

\newcommand{\coderelease}{\href{https://github.com/enzotarta/uncertainty-rate-distortion}{code release}}

\newtheorem{proposition}{Proposition}
\newtheorem{theorem}{Theorem}
\newtheorem{corollary}{Corollary}
\newtheorem{lemma}{Lemma}

\title{Uncertainty as an Underconstrained Axis in Lossy Compression}

\author{Enzo Tartaglione\\LTCI, Télécom Paris, Institut Polytechnique de Paris, France\\CNR-ISASI, Italy\\
\texttt{enzo.tartaglione@telecom-paris.fr}
}

\begin{document}

\maketitle

\begin{abstract}
Classical rate-distortion theory minimises expected distortion at a given coding rate but does not constrain the \emph{uncertainty} of the reconstructed signal at the decoder. Predictive uncertainty $U$ is here formalised as the conditional variance of the reconstruction given the source, and shown to be an underconstrained degree of freedom of RD-optimal compression with a measurable downstream effect: at matched rate and matched injected decoder-noise variance, moving a quarter of that variance from the background to the foreground costs up to $25$ mIoU points on average in downstream segmentation while pixel-space $U$ stays within $11\%$, with $89\%$ of (image, quality) pairs showing a significantly negative within-image slope of mIoU on $U$. A closed-form Uncertainty-Rate-Distortion surface and a single-letter converse for additive-noise channels under a Gaussian assumption with linear regression are derived. A region-importance spatial-URD functional also converts the spatial-allocation finding into a within-image predictor that generalises across two segmentation architectures, three rates, two codecs, and a different segmentation foundation model on a different dataset. Cross-task and cross-modality probes (BLIP captioning, CLIP zero-shot, NYU depth, LibriSpeech speech recognition) show that the spatial-URD prediction transfers to captioning and to speech recognition, and is weak or absent for zero-shot CLIP and monocular depth. Code and data are available at \url{https://github.com/enzotarta/uncertainty-rate-distortion}.
\end{abstract}

\section{Introduction}

Most stored and transmitted images, audio, and video are compressed with loss. The classical theory of Rate-Distortion (RD)~\cite{cover1999elements,shannon1959coding} prescribes the minimum bit rate $R$ at which a source can be transmitted under a given expected distortion $D$, and guides the design of codecs for image, video, audio, and speech.

The last decade has shifted compression towards learning-based solutions: neural codecs trained end-to-end on natural data~\cite{balle2018variational,cheng2020learned,ladune2023cool} now exceed hand-designed counterparts on standard benchmarks at low and mid bitrates, and enable generative compression for extremely low bitrates~\cite{agustsson2019generative,mentzer2020high} and downstream-task-aware coding. They are also increasingly ``stochastic'', sampling reconstructions from a learned conditional distribution rather than committing to a single estimate, which exposes design degrees of freedom classical RD theory does not address.

The dominant theoretical framework for these stochastic decoders is Rate-Distortion-Perception (R-D-P)~\cite{blau2019rethinking}, which constrains the marginal of the reconstruction. However, this leaves a complementary degree of freedom unspecified: \emph{how much per-source reconstruction variance the decoder commits to at a given rate}. Multiple reconstruction distributions can achieve the same $(R,D)$ while differing substantially in their conditional variance, and where this variance is placed can change the downstream task performance substantially, even when the injected amount is held fixed.

\begin{figure}[t]
\centering
\includegraphics[width=\linewidth]{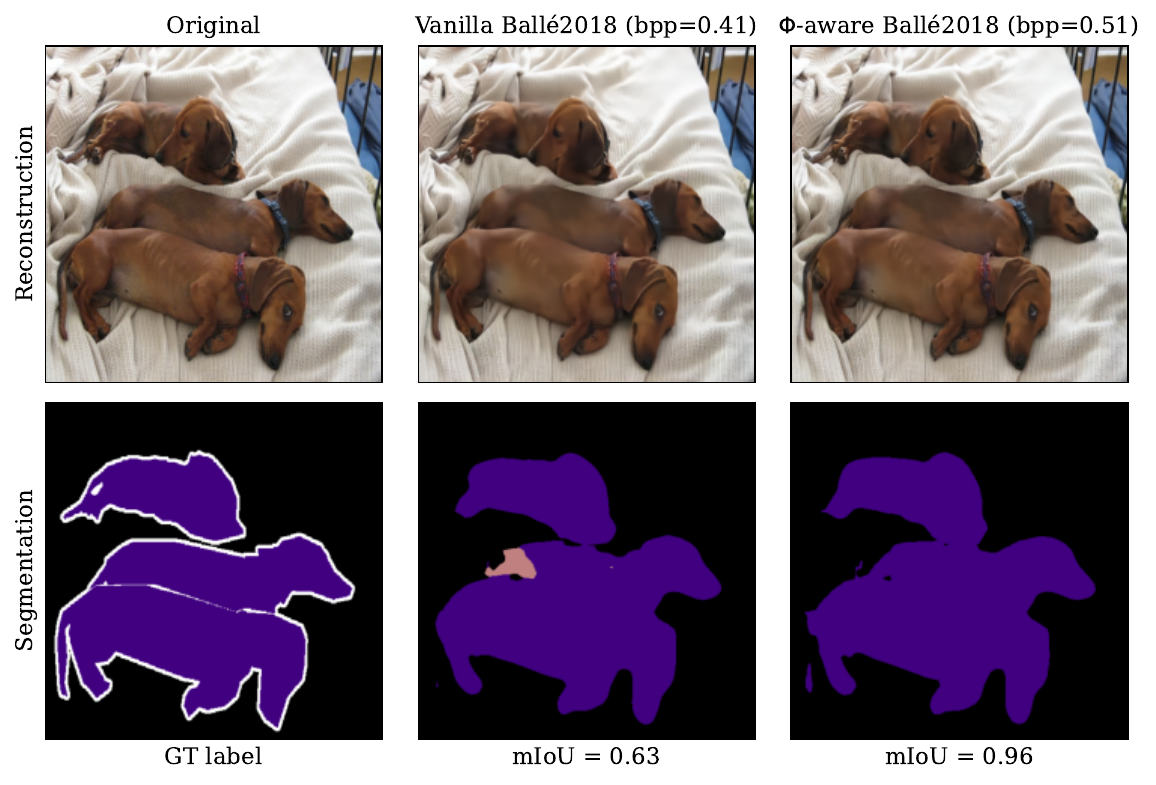}
\caption{Illustrative example of spatial allocation of reconstruction distortion. Vanilla Ballé2018~\cite{balle2018variational} at $q\!=\!4$ (centre) vs.\ a saliency-weighted-MSE fine-tune of the same architecture (right; ``$\Phi$-aware''~\cite{qin2020u2net}). Both decodings are deterministic ($U\!=\!0$), so this figure shows the allocation of $D(p)$, not of $U(p)$, and the pixel difference is below visual threshold, yet DeepLabV3 flips from mIoU $0.63$ ($0.41$\,bpp) to $0.96$ ($0.51$\,bpp).}
\label{fig:teaser}
\end{figure}

In this work, such a missing degree of freedom is named \emph{predictive uncertainty} $U$, being the conditional variance of the reconstruction given the source and the bitstream. Its interplay with rate and distortion is here studied, under what is named ``the URD framework''. A closed-form URD surface for the canonical Gaussian source is derived, and two class-conditional converses are proven, written under a common Cauchy-Schwarz decomposition. Empirically, we observe that at a fixed $U$, its spatial allocation substantially changes the downstream cost. Besides, the same region-importance principle governs how a fine-tuned codec allocates distortion (Fig.~\ref{fig:teaser}), and the same axis is observable in off-the-shelf foundation-model inference via standard sampling-temperature hyperparameters. The contributions are the following:
\begin{itemize}\setlength{\itemsep}{2pt}
  \item A binary-source one-parameter decoder family realising every $U\!\in\![0, \frac{1}{4}]$ at the same RD-optimum (Prop.~\ref{prop:existence}, Sec.~\ref{sec:formal}), and a closed-form URD surface for the Gaussian source with a unique non-zero parametric optimum at every rate within the Gaussian test-channel family (Prop.~\ref{prop:gaussian_urd}, Cor.~\ref{cor:ustar}, Sec.~\ref{sec:analy}).

  \item Two class-conditional single-letter converses, written under a common Cauchy-Schwarz decomposition: a two-branch $D\!\ge\!D^\star(R,U)$ in the rate-binding regime (lower branch $D\!\ge\!U$ in the saturation regime) for additive-noise / linear-mean channels (Th.~\ref{thm:converse}), and $D\!\ge\!D_{\mathrm{LM}}(K)\!+\!U$ for $K$-level scalar quantizers via Lloyd-Max (Th.~\ref{thm:atomic_converse}); the achievable URD region of the union of these two classes is the lower envelope of the two bowls (Cor.~\ref{cor:envelope}, Sec.~\ref{sec:converse}).

  \item A region-importance spatial-URD functional $\Phi_{\mathrm{fg}}$. At matched injected variance, mIoU falls monotonically as the share of noise on the foreground grows. Used as a saliency weight on the training distortion of Ballé2018~\cite{balle2018variational}, the same principle gives small rate-matched gains, no better than an MS-SSIM-trained Ballé2018 (Sec.~\ref{sec:ill_spatial_phi}).
\end{itemize}
Globally, the contribution is of an explanatory nature. URD identifies a degree of freedom that existing objectives leave free and explains why several existing techniques (saliency- and perceptually weighted losses, sampling temperature) move along it; here, a new state-of-the-art codec is not proposed.
\section{Background and Related Work}
\label{sec:concepts}

\paragraph{Rate-distortion theory and what it leaves unspecified.}
Shannon's rate-distortion (RD) function $R(D)$~\cite{cover1999elements,shannon1959coding} characterises the minimum rate at which a source $X\sim p(x)$ can be coded so that the \emph{expected} distortion $\mathbb{E}[d(X, \hat X)]$ is below $D$. For the Gaussian source under MSE, $D(R) = \sigma^2 2^{-2R}$~\cite{berger2003rate}; modern neural codecs target this trade-off via end-to-end variational training~\cite{balle2018variational,cheng2020learned,minnen2018joint}. The RD objective constrains only the \emph{mean} of the per-source distortion: the conditional reconstruction distribution $p(\hat x \mid x, b)$ has higher-order statistics (variance, mode count) that classical RD leaves unspecified~\cite{cover1999elements}. Two codecs achieving identical $(R, D)$ may differ in per-image variability of $\hat X$, with no RD-level principle for choosing between them. This degree of freedom is the focus of the present paper. We distinguish three forms of uncertainty that are typically conflated.

\paragraph{Aleatoric uncertainty.}
It consists of irreducible variability inherent in the source itself~\cite{kendall2017uncertainties}: in compression, this arises from sensor noise~\cite{foi2008practical}, texture randomness~\cite{portilla2000parametric}, or fine-scale variations that cannot be predicted deterministically from coarser representations. Classical RD theory implicitly accommodates aleatoric uncertainty through expected distortion~\cite{berger2003rate,cover1999elements} by treating the source as a random variable, but does not distinguish it from other sources of variability in the reconstruction.

\paragraph{Epistemic uncertainty.}
Unlike the aleatoric one, this consists of incomplete knowledge or limited modelling capacity~\cite{gal2016dropout,kendall2017uncertainties}, in principle reducible with more data, expressivity, or supervision. In learned compression systems, it stems from finite training data, restricted model expressiveness~\cite{balle2018variational,cheng2020learned}, or train-test distribution shift, and may also surface in generative-compression setups~\cite{bachard2024coclico,bordin2023semantic}. Classical compression objectives do not explicitly regulate this form, though it can be addressed with Bayesian or ensemble methods orthogonal to RD design.

\paragraph{Reconstruction-induced uncertainty.}
A third form, intrinsic to lossy compression itself: even with a deterministic source and a perfectly specified model, multiple reconstructions may be consistent with the same compressed representation~\cite{kendall2017uncertainties}. This arises from quantization, stochastic decoding (sampling rather than committing to a single $\hat x$), or underspecified inverse mappings from compressed representations to signal space~\cite{kaipio2005statistical}. It is distinct from common randomness between encoder and decoder~\cite{balle2025good}, which is a shared resource intentionally exploited; reconstruction-induced uncertainty persists when no such resource is shared. It is also distinct from aleatoric noise in the source and from epistemic uncertainty about the model: it survives perfect source knowledge and optimal coding, and is the degree of freedom that classical RD theory leaves unconstrained. \emph{The body of this paper analyses this third form exclusively}, formalising it as the conditional variance $U = \mathbb{E}[\mathrm{Var}(\hat X | X)]$ and characterising its trade-off with $R$ and $D$.

\paragraph{Related frameworks.}
The closest framework is the Rate-Distortion-Perception (R-D-P) tradeoff of Blau and Michaeli~\cite{blau2019rethinking}, which extends RD with a perception term $P\!=\!d(p_{\hat X}, p_X)$ on the \emph{marginal} of $\hat X$ and anchors the generative-compression literature~\cite{agustsson2019generative,mentzer2020high}. $P$ and $U$ are different objects: $P$ constrains the marginal, $U$ the conditional $p(\hat x\mid x)$; the URD-optimal $U^\star$ and the perfect-perception locus $U_{P=0}$ never coincide at $R\!>\!0$ (App.~\ref{app:rdup}). They are not independent, however: in the scalar Gaussian test-channel family, fixing $R$ ties $U$ to the reconstruction variance ($\mathrm{Var}(\hat X)\!=\!U\,2^{2R}$), and on $U\!\in\![U^\star, U_{P=0}]$ the URD bowl coincides with the Gaussian R-D-P function under $W_2$ perception~\cite{zhang2021universal}. What URD adds in this paper is the class-conditional analysis below and, empirically, the spatial allocation of $U$, which scalar $U$ does not capture (Sec.~\ref{sec:ill_spatial_phi}).  Prop.~\ref{prop:existence} shows fixing $(R, D)$ leaves $U$ free across an admissible interval, and Thms.~\ref{thm:converse},~\ref{thm:atomic_converse} give class-conditional lower bounds $D\!\ge\!f(R,U)$. Modern neural codecs based on variational priors~\cite{balle2018variational,minnen2018joint} and stochastic decoders such as conditional diffusion compression~\cite{yang2023lossy} and Cool-Chic~\cite{ladune2023cool} expose decoder-side stochasticity but provide no theoretical control over its magnitude, leaving them implicitly on the URD axis without a principle for choosing where. Bayesian deep-learning treatments of uncertainty~\cite{gal2016dropout,kendall2017uncertainties} address parameter uncertainty $\theta$ by marginalising it into a predictive distribution; URD is the reconstruction-induced axis at fixed $\theta$, surviving perfect knowledge of source and model.

\section{A URD Perspective}
\label{sec:theory}

\subsection{Preliminaries}
\label{sec:formal}

Let $X\sim p(x)$ be a source signal and $\hat X$ a reconstruction produced from a finite-rate representation. Classical RD theory minimises $R + \lambda D$ with $D = \mathbb{E}[d(X,\hat X)]$, a constraint on the \emph{expectation} of distortion only, leaving higher-order statistics of $p(\hat x | x)$ unconstrained.

\indent\textbf{Definition 1.} \emph{Predictive uncertainty is the per-source variance of the reconstruction over decoder (and any encoder) randomness: $U(x) = \mathrm{Var}(\hat X\mid X=x)$, with scalar summary $U = \mathbb{E}[U(X)]$, i.e. the total conditional variance $\mathbb{E}[\mathrm{Var}(\hat X | X)]$ used by the theoretical bounds (Sec.~\ref{sec:analy}); with a deterministic encoder $U(x)$ equals $\mathrm{Var}(\hat X\mid b(x))$. $U$ is defined at the decoder and should not be conflated with entropy models used for coding latent variables (App.~\ref{app:multimedia}).}

\begin{proposition}[Existence of an underconstrained uncertainty axis]
\label{prop:existence}
There exist sources and distortion measures for which multiple RD-optimal solutions yield identical $(R, D)$ but different predictive uncertainty.
\end{proposition}

\emph{Proof.} Take $X\in\{0,1\}$ uniform, $\ell_1$ distortion, zero rate. Any distribution supported on $[0, 1]$ achieves the RD optimum $D^\star(0) = 1/2$, since $\tfrac12|\hat x|+\tfrac12|1-\hat x|$ equals $\tfrac12$ on $[0,1]$ and exceeds it outside. The family $\hat X_\alpha$ placing mass $\tfrac{\alpha}{2}$ at each endpoint and $1-\alpha$ at $\tfrac{1}{2}$ is supported on $[0,1]$ for every $\alpha\in[0,1]$, hence each $\hat X_\alpha$ is RD-optimal. The conditional variance $U_\alpha = \alpha/4$ varies continuously over $[0, 1/4]$ as $\alpha$ sweeps $[0, 1]$, so $U$ is not pinned down by RD optimality. \qed 

\indent The reason is that the $\ell_1$ RD optimum at zero rate is attained by infinitely many distributions, and $U$ varies freely among them. The same decoupling arises in the practically relevant Gaussian-source / MSE setting when the reconstruction is allowed to be stochastic (Sec.~\ref{sec:analy}).

\subsection{Gaussian URD Surface}
\label{sec:analy}

\begin{proposition}[URD trade-off for Gaussian sources]
\label{prop:gaussian_urd}
Let $X \sim \mathcal{N}(0,\sigma^2)$, MSE distortion, $U = \mathbb{E}[\mathrm{Var}(\hat{X} \mid X)]$. For Gaussian test channels $\hat X = \alpha X + Z$ with $Z\sim\mathcal{N}(0, U)$ independent of $X$, the minimum achievable distortion at rate $R \ge 0$ and $U \in [0,\, \sigma^2/(2^{2R}-1)]$ is
\begin{equation}
D^{\star}(R,U) \;=\; \bigl(\sigma - \sqrt{U(2^{2R}-1)}\bigr)^{\!2} + U.
\label{eq:urd_surface}
\end{equation}
\end{proposition}

\begin{corollary}[Parametric optimum has non-zero uncertainty]
\label{cor:ustar}
The minimum of $D^{\star}(R,U)$ over $U\ge 0$ is uniquely achieved at $U^{\star} = \sigma^2(2^{2R}-1)/2^{4R} > 0$, with $D^{\star}(R,U^{\star}) = \sigma^2 2^{-2R}$. For any $U \neq U^\star$, $D^\star(R, U) > \sigma^2 2^{-2R}$.
\end{corollary}

\begin{figure}[t]
\centering
\includegraphics[width=0.8\linewidth]{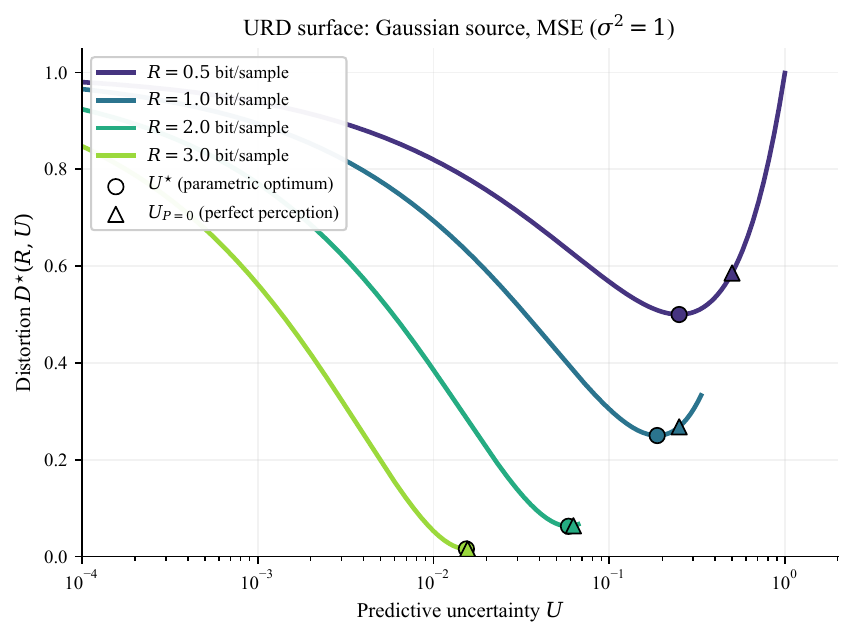}
\caption{URD trade-off surface $D^{\star}(R,U)$ for a Gaussian source ($\sigma^2=1$) at four coding rates. Filled circles mark the parametric optimum $U^{\star}$. Open triangles mark the perfect-perception locus $U_{P=0}$ of the Rate-Distortion-Perception framework~\cite{blau2019rethinking} (App.~\ref{app:rdup}): $U_{P=0}\!>\!U^\star$ at every rate, so the URD-optimal and perfect-perception decoders never coincide. }
\label{fig:urd_surface}
\end{figure}

Fig.~\ref{fig:urd_surface} shows the bowl at four rates with $U^\star$ marked, and overlays the perfect-perception locus $U_{P=0}\!=\!\sigma^2 2^{-2R}$ of R-D-P~\cite{blau2019rethinking}: $U_{P=0}\!>\!U^\star$ at every $R\!>\!0$, so the distortion-optimal and perfect-perception decoders differ. Within this scalar family, the two frameworks are tied: on $U\!\in\![U^\star, U_{P=0}]$ the bowl coincides with the Gaussian R-D-P function under $W_2$ perception~\cite{zhang2021universal} (App.~\ref{app:rdup}).\\
\textbf{Class-conditional structure.} The classical RD function itself is source-and-distortion-class-conditional, with different closed forms across (Gaussian, MSE), (Bernoulli, Hamming), etc.~\cite{cover1999elements}; the achievable URD frontier is analogously channel-class-conditional. Prop.~\ref{prop:gaussian_urd}'s bowl is sharp within the Gaussian test channel family, while $K$-level Lloyd-Max scalar quantisers (Th.~\ref{thm:atomic_converse}) and non-linear posterior-mean decoders (Sec.~\ref{sec:ill}) cut beneath on parts of the $U$ axis. The two operationally relevant classes, additive-noise / linear-mean (Th.~\ref{thm:converse}) and discrete-output (Th.~\ref{thm:atomic_converse}), are written under a common Cauchy-Schwarz decomposition (App.~\ref{app:converse}), with their lower envelope the achievable region under the union of these two classes (Cor.~\ref{cor:envelope}; an entropy-coded scalar quantiser with more than $\lfloor 2^R\rfloor$ levels can undercut it). Cor.~\ref{cor:ustar}'s strict $U^\star$ also requires the per-symbol constraint $\mathrm{Var}(\hat X|X{=}x){=}U$ a.e.; under the average constraint the left arm collapses by time-sharing (App.~\ref{app:converse}). More generally, $U^\star\!>\!0$ is a property of the single-letter test-channel family: a deterministic block code reaches $\sigma^2 2^{-2R}$ at $U\!=\!0$, and the role of shared versus private decoder randomness in such stochastic codes is analysed in~\cite{wagner2022rate}. Consistently, every practical codec we probe attains its minimum distortion at $U\!=\!0$ (Sec.~\ref{sec:ill}).

\subsection{Linear-Regression Converse}
\label{sec:converse}

\begin{lemma}[Gaussian noise minimises mutual information]
\label{lem:gauss_min_I}
Let $\tilde X\sim\mathcal{N}(0, V)$, $Z, Z'\perp\tilde X$ with $\mathbb{E}[Z]=\mathbb{E}[Z']=0$, $\mathrm{Var}(Z)=\mathrm{Var}(Z')=U$, $Z'\sim\mathcal{N}(0,U)$. Then $I(\tilde X; \tilde X + Z')\le I(\tilde X; \tilde X + Z)$, with equality iff $Z$ is Gaussian (the worst-additive-noise property~\cite{diggavi2001worst}).
\end{lemma}

\begin{theorem}[URD converse for additive-noise / linear-regression channels]
\label{thm:converse}
Let $X\sim\mathcal{N}(0,\sigma^2)$ and let $\hat X = m(X) + Z$ with $m(X)=\mathbb{E}[\hat X | X]$, $Z\perp X$, $\mathbb{E}[Z]=0$, $\mathrm{Var}(Z) = U$. Under MSE, rate constraint $I(X;\hat X)\le R$, \emph{and the linearity assumption} $m(x) = \beta x$ for some $\beta\in[0,1]$:
\begin{equation}
D \;\ge\; \begin{cases}
D^{\star}(R, U) = \bigl(\sigma - \sqrt{U(2^{2R}-1)}\bigr)^{2} + U, & U \in [0,\, \sigma^2/(2^{2R}-1)],\\
U, & U > \sigma^2/(2^{2R}-1),
\end{cases}
\label{eq:converse}
\end{equation}
with equality on the upper branch iff $\beta = \alpha^{\star} = \sqrt{U(2^{2R}-1)}/\sigma$ and $Z\sim\mathcal{N}(0, U)$, and on the lower branch (large-$U$ regime) iff $\beta = 1$ saturates the box constraint.
\end{theorem}

\emph{Proof sketch.} With $m(x)\!=\!\beta x$ and $Z\!\perp\!X$, Lemma~\ref{lem:gauss_min_I} gives $|\beta|\!\le\!\alpha^\star$ and $D\!\ge\!D^\star(R,U)$. Above $U^\star$ the linearity assumption can be dropped: a Gaussian-extremality argument (Th.~\ref{thm:nonlinear}, App.~\ref{app:converse}) extends $D\!\ge\!D^\star(R, U)$ to all finite-variance channels for $U\!\ge\!U^\star$, with equality iff $\mathbb{E}[\hat X|X]$ is linear and $\hat X|X$ Gaussian. Below $U^\star$ the universal bound weakens to the Shannon limit $\sigma^2 2^{-2R}$, which deterministic block codes reach at $U\!=\!0$: single-letter $K$-level Lloyd-Max quantisers cut beneath the bowl on the left arm ($64\%$ violation at $R\!=\!1$, $U\!\to\!0$) and posterior-mean decoders cut beneath on natural images (Sec.~\ref{sec:ill}); the discrete-output regime is governed by Th.~\ref{thm:atomic_converse}, with achievable URD region of the two classes the lower envelope (Cor.~\ref{cor:envelope}).

\subsection{Non-Gaussian Sources}
\label{sec:nongauss}

\begin{proposition}[URD upper envelope for finite-variance sources]
\label{prop:envelope}
Let $X$ be a zero-mean source with $\sigma^2 < \infty$ and $\hat X = \alpha X + Z$ with $Z\sim\mathcal{N}(0, U)$, $Z\perp X$, $\alpha\in[0, 1]$, $U > 0$. Under MSE, $D = (1-\alpha)^2\sigma^2 + U$ and $R(\alpha, U; X)\le \tfrac{1}{2}\log_2((\alpha^2\sigma^2 + U)/U)$, with equality iff $X$ is Gaussian. Consequently $D^\star_X(R, U)\le D^\star_{\mathrm{Gauss}}(R, U)$ for all $R\ge 0$ and admissible $U$.
\end{proposition}

Within this additive-Gaussian-noise family, the Gaussian bowl upper-bounds the bowl of any finite-variance source under MSE: non-Gaussian sources can only achieve a tighter bowl, never a worse one. As a concrete instance, the Laplacian source $X\sim\mathrm{Laplace}(0, b)$ admits a closed-form Laplace-Gaussian density permitting numerical evaluation of $R(\alpha, U; X)$; the largest relative gap to the Gaussian envelope over $U$ grows from $0.2\%$ at $R = 0.25$ bits to $26\%$ at $R = 2$ bits.

\subsection{A Spatial-URD Functional}
\label{sec:phi_theory}

The scalar $U$ collapses per-position variance into a single number, losing the distinction between ``noise on a region the downstream model relies on'' and ``noise on a region the downstream model ignores.'' For loss $L_f$ on a deterministic decoding $x_{\mathrm{det}}$ under zero-mean noise the first-order Taylor term vanishes in expectation, so the leading contribution to $\mathbb{E}[\Delta L_f]$ is the second-order Hessian trace; with the standard Gauss-Newton diagonal approximation (App.~\ref{app:phi_derivation}) this gives the general predictor $\Phi_{w_f}[U]\!=\!\int w_f(p)\,U(p)\,dp$ with $w_f$ the Gauss-Newton loss sensitivity; its empirical-Fisher proxy $\|\nabla_x\ell(f(x_{\mathrm{det}}),y_{\mathrm{GT}})\|_p^2$ is dominated on natural images by sparse high-gradient pixels near object boundaries. A binary coarsening replaces this noisy field by a region indicator; for per-pixel classifiers under cross-entropy we take the GT segmentation foreground as that region, a modelling choice motivated (App.~\ref{app:phi_derivation}) and tested below. This gives
\begin{equation}
\Phi_{\mathrm{fg}}[U(\cdot)] \;=\; \int_{p\,\in\,\mathrm{fg}} U(p)\,dp,
\label{eq:phi_fg}
\end{equation}
with a deployable U$^2$-Net~\cite{qin2020u2net} saliency proxy in place of the GT mask (Sec.~\ref{sec:ill_spatial_phi}). $\Phi_{\mathrm{fg}}$ is the segmentation instance of $\Phi_{w_f}$ with $w_f$ replaced by the indicator of a task region $M^\star_f$; cross-task lifts and its limits are tested in Sec.~\ref{sec:ill_spatial_phi}.

\section{Empirical Study}
\label{sec:ill}

Throughout, Ballé2018 denotes the factorized-prior model of~\cite{balle2018variational} (CompressAI \texttt{bmshj2018-\allowbreak factorized}). Protocols and full results that do not fit here are in the \coderelease. The right-arm prediction of Prop.~\ref{prop:gaussian_urd} ($D$ rises monotonically in $U$ at every rate) is consistent with Ballé2018 + Kodak~\cite{balle2018variational,kodak} across six quality levels: PSNR is rate-ordered at low $U$ and collapses to a common right-arm at $U\!\gtrsim\!10^{-2}$ (within $1$\,dB), with negligible $U$ already costing several dB; here $D\!\approx\!D_{\mathrm{det}}\!+\!U$, which lies below the bowl calibrated to the codec's deterministic distortion at small $U$ and above it at larger $U$. The rest of this section studies the image-by-image downstream cost of decoder uncertainty (Sec.~\ref{sec:ill_downstream}), spatial allocation as the dominant axis (Sec.~\ref{sec:ill_spatial_phi}), and the URD axis in deployed foundation models (Sec.~\ref{sec:ill_natural}). 

\begin{figure}[t]
\centering
\includegraphics[width=0.85\linewidth]{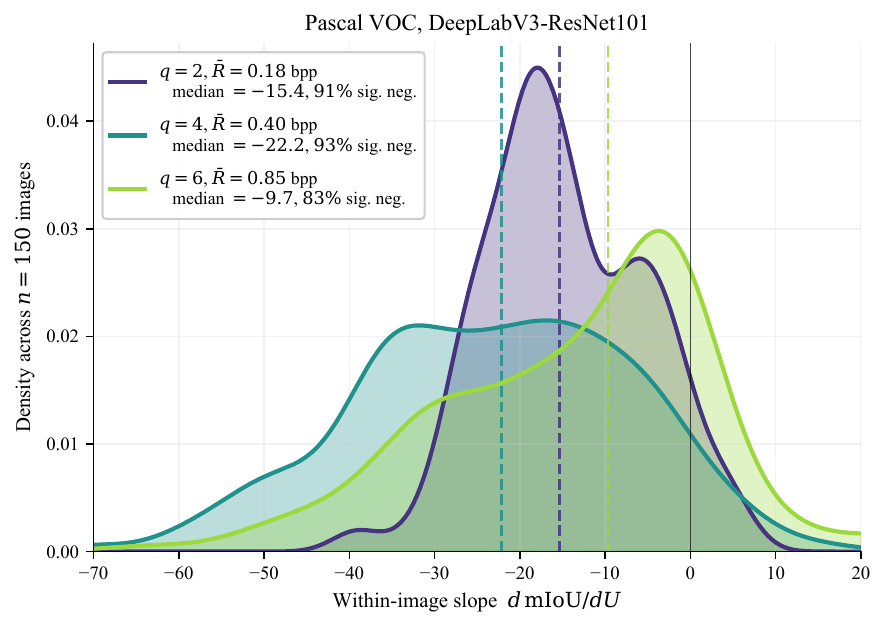}
\caption{Pascal VOC 2012 segmentation~\cite{chen2017rethinking,everingham2010pascal}, $150$ images, Ballé2018~\cite{balle2018variational} at $q\in\{2,4,6\}$, DeepLabV3-ResNet101. Per-image within-image regression slopes $d\,\mathrm{mIoU}/dU$ are concentrated on the negative half-line at every rate; $83$-$93\%$ of slopes are significantly negative ($p<0.05$). Vertical dashed lines mark per-rate medians.}
\label{fig:urd_downstream}
\end{figure}

\subsection{Decoder uncertainty has a measurable downstream cost}
\label{sec:ill_downstream}

We evaluate semantic segmentation on Pascal VOC 2012~\cite{everingham2010pascal} with DeepLabV3-ResNet101~\cite{chen2017rethinking} pretrained on COCO+VOC. For each of $150$ validation images, the Ballé2018~\cite{balle2018variational} latent is fixed, decoder noise of standard deviation $\tau\in\{0, 0.1, 0.3, 0.8, 1.6\}$ is injected, $K=15$ stochastic reconstructions per $\tau$ are passed through the segmentation network, and per-image mIoU is recorded. Within-image regression of mIoU on $U$ across all noise levels (the deterministic decode included) produces a strongly negative slope distribution (Fig.~\ref{fig:urd_downstream}): median slopes $-15.4, -22.2, -9.7$ at $q=2, 4, 6$ respectively, with $89\%$ (pooled; $83$-$93\%$ per rate) of slopes significantly negative (one-sided $p < 0.05$). Wilcoxon signed-rank test on the pooled $450$ slopes rejects the null at $p < 10^{-65}$. Mean mIoU loss at $q=2$ is $-0.150$ (95\% bootstrap CI strictly below zero). \emph{Adding decoder uncertainty at a fixed rate (constant bitstream, latent perturbed) monotonically and significantly degrades downstream segmentation performance.} Because the injected noise is independent of the deterministic decode, $D\!\approx\!D_{\mathrm{det}}\!+\!U$ here, so this experiment does not separate the cost of $U$ from that of $D$: regressing mIoU jointly on $(D,P,U)$ gives no negative coefficient on $U$, and within $D\!\times\!P$ bins the slope on $U$ is not significant. Sec.~\ref{sec:ill_spatial_phi} holds the injected variance fixed and varies only its allocation.

\subsection{Spatial allocation of $U$ governs downstream cost}
\label{sec:ill_spatial_phi}

\begin{figure}[t]
\centering
\includegraphics[width=\linewidth]{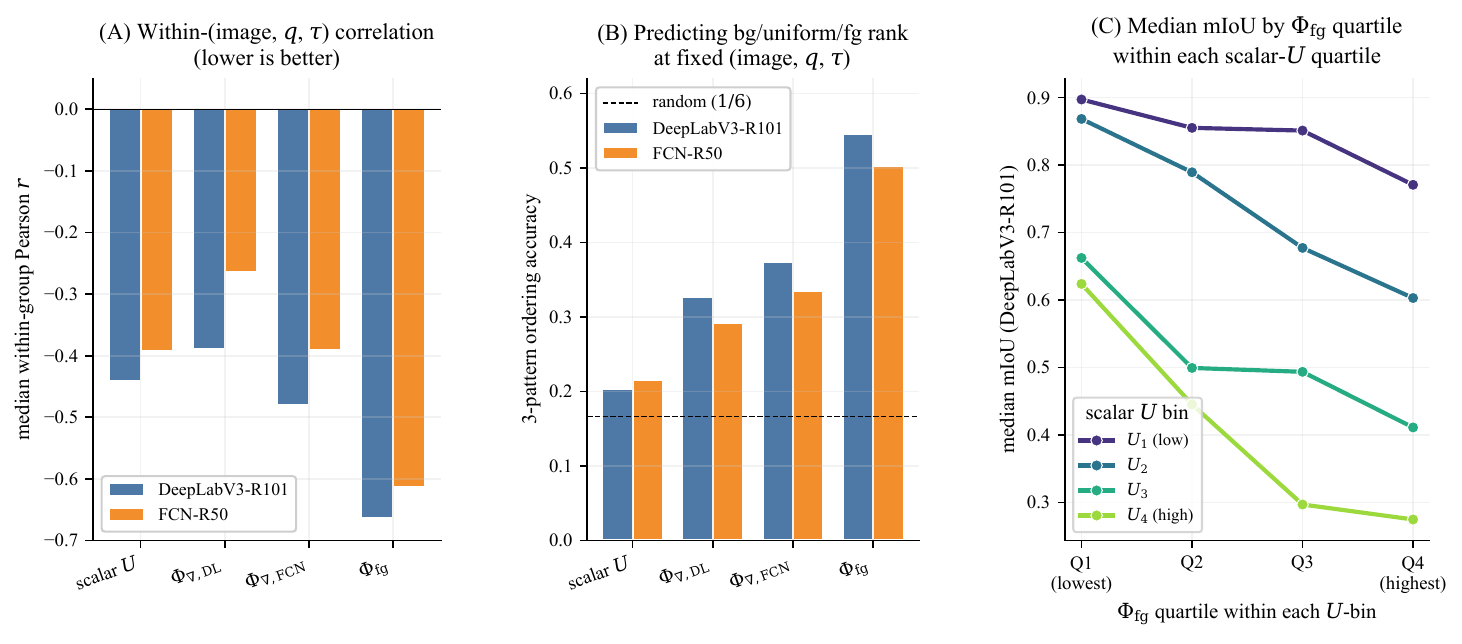}
\caption{Spatial-URD result on the Pascal VOC isolation experiment ($300$ images, $q\in\{2,4,6\}$, two segmentation models, $n=2700$ triples). \textbf{(A)} Median Pearson $r$ between mIoU and each predictor within (image, $q$, $\tau$) groups. \textbf{(B)} 3-pattern (bg/uniform/fg) ordering accuracy. \textbf{(C)} Matched-$U$ stratification: within each scalar-$U$ quartile, $\Phi_{\mathrm{fg}}$ further partitions median DL mIoU monotonically.}
\label{fig:urd_spatial_phi}
\end{figure}

The theory of Sec.~\ref{sec:theory} fixes the best \emph{scalar} operating point. Here the total injected variance is fixed and only \emph{where} it sits changes, which scalar $U$, having no spatial structure, cannot describe.

\textbf{Setup.} For each of $300$ Pascal VOC images, Ballé2018~\cite{balle2018variational} at $q\in\{2,4,6\}$, three nominal noise scales $\tau_{\mathrm{base}}\in\{0.4, 0.8, 1.6\}$, decoder-side latent noise is injected under three spatial allocations: \emph{uniform} (everywhere), \emph{fg-only} (latent positions whose receptive field overlaps the GT foreground), and \emph{bg-only} (the complementary mask). The per-position scale is $\tau_{\mathrm{base}}/\sqrt{p}$, where $p$ is the active-mask fraction, holding total injected latent variance constant. Partial patterns interpolate between the two: weights $r$ and $\sqrt{1-r^2}$ on independent fg-only and bg-only fields put a fraction $r^2$ of the injected variance on the foreground, $r\!\in\!\{0.25, 0.5, 0.75\}$, at the same total. Ten stochastic decodes per (image, pattern, $\tau$) yield per-sample $D$, $P$, scalar $U$, and mIoU; two segmentation models (DeepLabV3-ResNet101 and FCN-ResNet50, both COCO+VOC pretrained) are evaluated.

\textbf{Scalar $U$ is insufficient.} Total injected latent variance is held constant across allocations, so the same image at the same rate yields reconstructions with very different downstream cost. Pixel-space $U$ is not exactly matched: the decoder amplifies concentrated noise, so fg-only reconstructions carry a median (over images) $1.6$-$1.8\times$ the pixel-space $U$ of bg-only, while uniform carries slightly less ($0.93$-$0.95\times$). The most closely matched comparison is the partial family: from bg-only to $r\!=\!0.5$ (a quarter of the variance on the foreground), pixel-space $U$ stays within $0.89$-$1.04\times$ of bg-only, yet mean DL mIoU drops by $13$-$25\%$ at $\tau_{\mathrm{base}}\!=\!1.6$, and it decreases monotonically along bg-only $\to r\!=\!0.25\to0.5\to0.75\to$ fg-only in all nine $(q,\tau)$ settings. At $\tau_{\mathrm{base}}\!=\!1.6$ and $q\!=\!4$, swapping uniform for fg-only costs $\Delta\mathrm{mIoU}_\mathrm{DL}\!=\!$$-0.109$ (Wilcoxon $p\!<\!10^{-17}$); swapping uniform for bg-only \emph{gains} $+0.253$ ($p\!<\!10^{-42}$); uniform and bg-only are the near-matched pair. On an illustrative image, fg-only and bg-only at matched injected variance (pixel-space $U$ $0.022$ vs.\ $0.017$) yield mIoU $0.21$ vs.\ $0.99$, a $78\%$ gap within-image swing; this image is near the top of the distribution (98th percentile), and the median swing over the $300$ images is $41\%$.

\textbf{Validating the predictors of Sec.~\ref{sec:phi_theory}.} Median Pearson $r$ within (image, $q$, $\tau$) groups: $\Phi_{\mathrm{fg}}$ at $-0.66$ (DL) / $-0.61$ (FCN), versus the gradient-based $\Phi_{\nabla,f}$ at $-0.39$/$-0.39$ and scalar $U$ at $-0.44$/$-0.39$ (Eq.~\ref{eq:phi_fg}, Fig.~\ref{fig:urd_spatial_phi} left). 3-pattern ordering accuracy across $2700$ triples: $\Phi_{\mathrm{fg}}$ at $54.6\%$/$50.3\%$, $\Phi_{\nabla, f}$ at $32.6\%$/$33.4\%$, scalar $U$ at $20.3\%$/$21.5\%$ (chance $16.7\%$); accuracy is stable across rates ($55.4\%, 55.4\%, 52.9\%$ at $q\!=\!2,4,6$ for DL). Because the patterns are built from the same foreground mask, $\Phi_{\mathrm{fg}}$ predicts the order bg-only $\succ$ uniform $\succ$ fg-only in $99.8\%$ of triples; its accuracy is therefore the frequency with which that damage order is realised, and the informative contrast is with scalar $U$, which stays close to chance. Adding the gradient saliency on top of the foreground mask gives almost no gain ($54.7\%$ vs.\ $54.6\%$ for DL), consistent with the coarsening argument of App.~\ref{app:phi_derivation}: the foreground mask alone carries the signal. Within each quartile of scalar $U$, $\Phi_{\mathrm{fg}}$ further partitions median mIoU monotonically (Fig.~\ref{fig:urd_spatial_phi}, right): in the highest-$U$ bin, $\Phi_{\mathrm{fg}}$-Q1 vs.\ Q4 differ by $0.35$ in median DL mIoU at matched scalar $U$.

\begin{figure}[t]
\centering
\includegraphics[width=\linewidth]{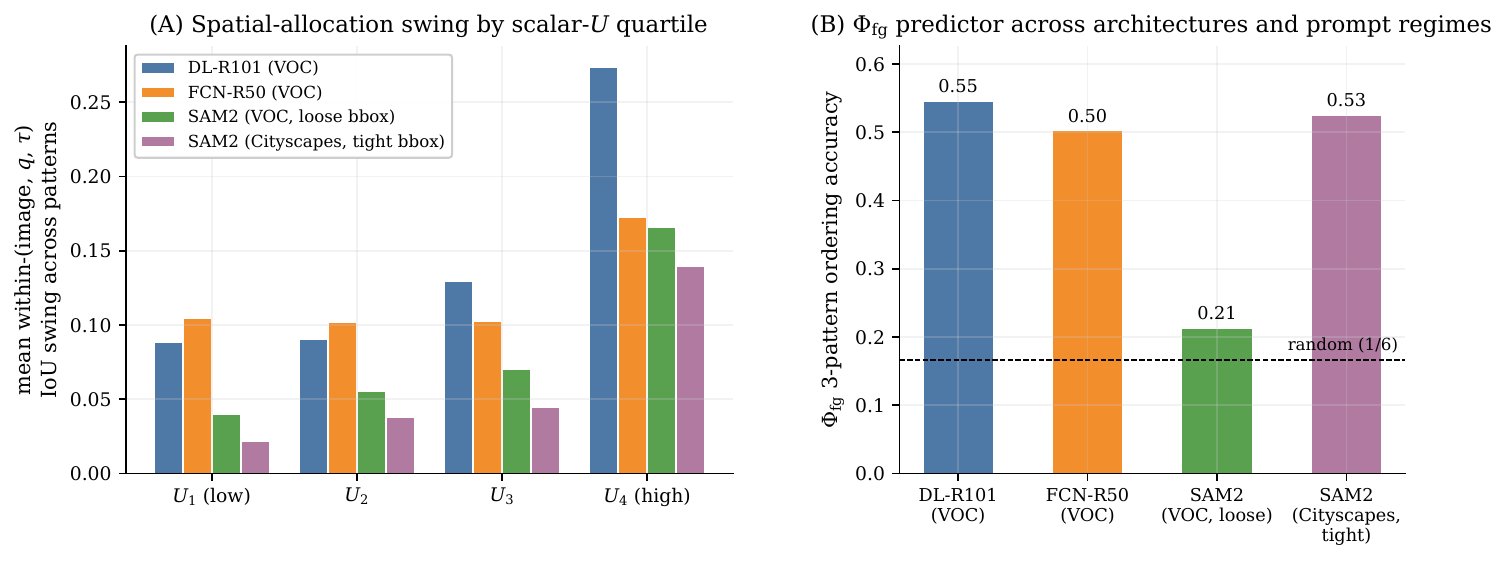}
\caption{$\Phi_{\mathrm{fg}}$ across architectures and datasets. \textbf{(A)} Within-(image, $q$, $\tau$) IoU swing across the three spatial allocations, by scalar-$U$ quartile. \textbf{(B)} $\Phi_{\mathrm{fg}}$ 3-pattern ordering accuracy: tight-prompt SAM2 on Cityscapes ($52.5\%$) is within $0.03$ of DL-R101 on VOC ($54.6\%$); loose-prompt SAM2 on VOC ($21.4\%$) collapses (the prompt-matching scope condition of Sec.~\ref{sec:ill_spatial_phi}).}
\label{fig:sam2_robustness}
\end{figure}

\textbf{Cityscapes robustness check (different dataset and architecture).} We re-run the spatial-isolation pipeline with SAM2.1-Hiera-Tiny~\cite{ravi2024sam2} on $300$ Cityscapes val~\cite{cordts2016cityscapes} images ($279$ usable), prompted with the bbox of the single largest annotated instance and using per-instance IoU between SAM2's mask and the GT instance mask as the metric. Mean $\Delta$IoU vs the deterministic baseline at $q\!=\!2,\tau\!=\!1.6$ is bg-only~$-0.022$, fg-only~$-0.165$, uniform~$-0.224$: \emph{any} allocation that touches the foreground damages IoU substantially while bg-only barely changes it, the qualitative $\Phi_{\mathrm{fg}}$ prediction. The strict bg$<$uniform$<$fg damage ranking that $\Phi_{\mathrm{fg}}$ would imply does not hold at the population mean (uniform is worse than fg-only here), but it is what $\Phi_{\mathrm{fg}}$ is designed to predict per-image triple: ordering accuracy across $2{,}637$ triples is $52.5\%$ versus $13.1\%$ for scalar $U$ (chance $16.7\%$), with median within-(image, $q$, $\tau$) $r\!=\!-0.63$\, within $0.03$ of DL-R101 on VOC ($54.6\%$, $r\!=\!-0.66$), so the framework transfers across both architecture (from semantic to instance segmentation) and dataset (from VOC objects to Cityscapes street scenes). The same SAM2 model fed loose multi-class bbox prompts on VOC produces $21.4\%$/sign-reversed $r$, consistent with the scope condition that the prompt must approximately match the task region (Fig.~\ref{fig:sam2_robustness}). $\Phi_{\mathrm{fg}}$'s predictive power therefore depends on the mask (GT or estimated saliency) matching the region the downstream model actually uses.

\textbf{Scope.} The result transfers across codecs (cheng2020~\cite{cheng2020learned} $52.4\%$/$47.1\%$), to a deployable U$^2$-Net saliency proxy, and cross-task to BLIP~\cite{li2022blip} captioning and Whisper-Encodec ASR; it is weak or absent for DepthAnything-V2~\cite{yang2024depthanythingv2} depth and CLIP~\cite{radford2021clip} zero-shot classification, which we read as a scope limit of $\Phi_{\mathrm{fg}}$.

\textbf{A $\Phi_{\mathrm{fg}}$-aware codec.}
As a complementary test for whether the same spatial-allocation principle \emph{emerges from gradient descent}, we fine-tune Ballé2018~\cite{balle2018variational} ($q\!\in\!\{2,3,4,5\}$) on VOC train with $\mathcal{L}_\Phi = \lambda\!\cdot\!255^2\!\cdot\!\mathbb{E}_p[(1+\alpha s(p))(x(p)-\hat x(p))^2] + \mathrm{bpp}$, $s$ an off-the-shelf U$^2$-Net saliency map. At $\alpha\!=\!2$, against a densified vanilla curve (four extra intermediate-rate checkpoints), the rate-matched change is FCN $\Delta\!\in\![-0.005,+0.015]$ and DL $\Delta\!\in\![+0.001,+0.009]$, significant (paired Wilcoxon $p\!<\!0.05$) for FCN at $3$ of $4$ rates and for DL at $1$ of $4$. In a separate $\alpha$-sweep at $q\!=\!4$ against the five pretrained vanilla points, $\alpha\!=\!2$ gains $+0.009$ DL / $+0.008$ FCN and the saliency-blind $\alpha\!=\!0$ fine-tune about half as much (not significant), but $\alpha\!=\!2$ is not significantly better than $\alpha\!=\!0$ either, so the experiment does not isolate the saliency weight. MS-SSIM-trained Ballé is equal or slightly better at every rate where both are available, except DL at $q\!=\!4$ ($0.782$ vs.\ $0.783$). We read this as a consistency check rather than a new codec objective: the codec is deterministic ($U\!=\!0$), so it tests the region-importance principle on the allocation of distortion, not of $U$. 

\subsection{URD in deployed foundation models}
\label{sec:ill_natural}

The codec experiments probe URD via constructed decoder-side perturbations. We complement them with off-the-shelf demonstrations that the axis exists: only the sampling temperature $T$ is varied on two deployed foundation models, $K\!=\!4$ decodes per (input, $T$); the larger is the Encodec+Whisper sweep (202 utterances). $U$ is the mean per-token Shannon entropy of the $T$-scaled categorical.

\begin{figure}[t]
\centering
\includegraphics[width=0.9\linewidth]{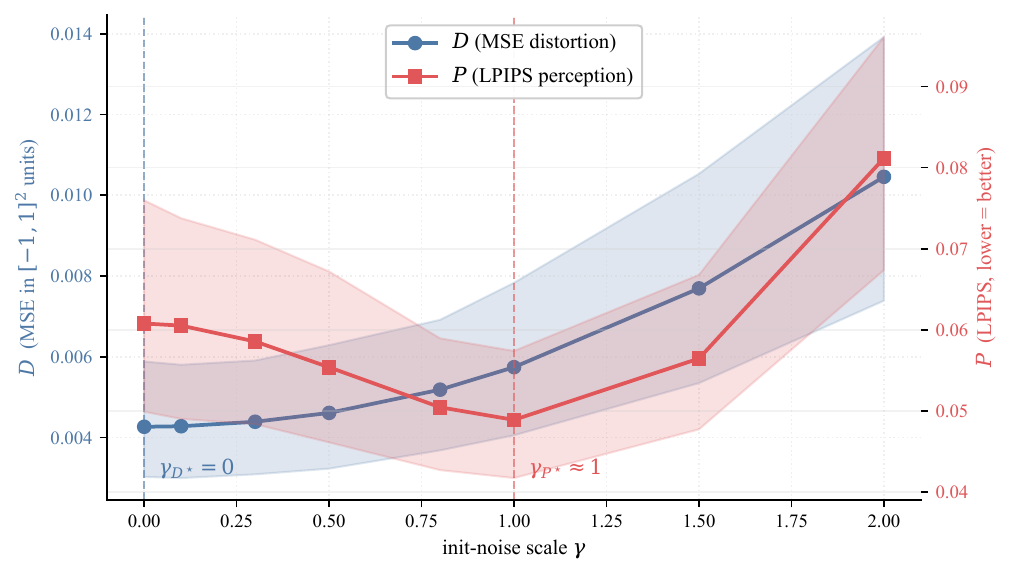}
\caption{MSE and LPIPS are minimised at different points of the decoder-noise scale $\gamma$ of a deployed diffusion codec (CDC~\cite{yang2023lossy}, LPIPS-trained, $\bar R\!=\!0.70$\,bpp on Kodak); shaded: $95\%$ bootstrap CIs over the $24$ images.}
\label{fig:cdc_left_arm}
\end{figure}

\textbf{ASR (Whisper-tiny.en + LibriSpeech~\cite{radford2022robust,panayotov2015librispeech}, $30$ utts).} Sweeping $T\!\in\!\{0, 0.3, 0.7, 1.0, 1.5\}$, WER is approximately flat at $\sim\!0.07$ for $T\!\le\!0.7$ and rises monotonically to $\mathbf{0.78}$ at $T\!=\!1.5$ ($\sim$$10.7\!\times$ degradation, the URD right-arm prediction), while $U_{\mathrm{audio}}$ spans more than two orders of magnitude on $T\!\in\![0.3, 1.5]$ (from $0.021$ to $4.09$ bits/tok); within-(utt, $T$) median $r$(WER, $U_{\mathrm{audio}})\!=\!+0.85$ ($95\%$ CI $[+0.68, +0.91]$, $67/83$ groups positive, sign test $p\!=\!7\!\times\!10^{-9}$).

\textbf{LLM reasoning (Qwen2.5-1.5B-Instruct~\cite{qwen2024qwen25} + GSM8K~\cite{cobbe2021gsm8k}, $30$ problems).} Sweeping $T\!\in\!\{0.1, 0.5, 1.0, 1.5\}$, mean accuracy declines gently ($0.63$, $0.60$, $0.50$) for $T\!\le\!1$ and collapses to $\mathbf{0.02}$ at $T\!=\!1.5$ ($2$ of $120$ generations correct) as mean $U_{\mathrm{tok}}$ grows from $0.026$ to $\mathbf{14.9}$ bits/tok ($\sim\!2.8$ orders of magnitude). The matched-$U$ per-token-$\Phi$ analogue requires explicit per-token temperature schedules (Sec.~\ref{sec:ill_spatial_phi}'s design) and is not isolable at $K\!=\!4$ uniform-$T$ samples; we report it only as evidence that the axis exists for LLMs, the collapse at $T\!=\!1.5$ being the only clear effect at this sample size.

\textbf{Cross-modal temporal-$\Phi$ (Encodec~\cite{defossez2022encodec} + Whisper, $202$ utts).} At matched scalar latent variance with a VAD-derived voice mask, mean $\Delta$WER at $\tau\!=\!1.6$ is voice-only $+0.097$, uniform $+0.067$, silence-only $+0.011$: noise on voice frames damages WER $\sim$$9\!\times$ more than on silence (paired Wilcoxon $p\!<\!10^{-24}$; silence-only is best on $82.7\%$ of $606$ triples vs.~$33.3\%$ chance). The spatial-allocation principle of Sec.~\ref{sec:ill_spatial_phi} transfers cross-modality. 

\textbf{Diffusion decoders.} CDC~\cite{yang2023lossy} decodes by DDIM iteration from $x_T\!=\!\gamma\varepsilon$; the MSE-distortion-optimal $\gamma_{D^\star}\!=\!0$ and LPIPS-optimal $\gamma_{P^\star}\!\approx\!1$ are different points on the same URD axis (Fig.~\ref{fig:cdc_left_arm}). This is the familiar tension between distortion and perceptual quality (LPIPS being a full-reference proxy for the latter, not the marginal divergence of R-D-P), observed here along the decoder-noise scale of a deployed codec with no constructed perturbation.

\paragraph{Limitations and scope.}\label{sec:limitations}
The closed-form URD surface and the right-arm extremality argument assume a Gaussian source under MSE; the finite-variance upper envelope (Prop.~\ref{prop:envelope}) and a numerical Laplacian benchmark cover other sources, but source-specific converses remain open, as does the lower branch of Th.~\ref{thm:converse} (still linear-mean). The two-bowl envelope (Cor.~\ref{cor:envelope}) is the achievable region of its two classes only: entropy-coded scalar quantisers can undercut it, and a converse over all discrete-output channels is open. $U^\star\!>\!0$ is a property of the test-channel family; the practical codecs we probe attain their minimum distortion at $U\!=\!0$. Empirically, $\Phi_{\mathrm{fg}}$ is task-class-specific: designed for per-pixel cross-entropy classifiers, it is weak or absent on CLIP and DepthAnything-V2 and on SAM2 collapses when the prompt does not approximately match the task region. The codec validation covers Ballé2018~\cite{balle2018variational} / cheng2020~\cite{cheng2020learned}; transformer and diffusion-prior codecs are open. Finally, the foundation-model probes only show that the axis exists; matched-$U$ per-token-$\Phi$ schedules isolable at small $K$ are future work.

\section{Conclusion}
\label{sec:conclusion}

Classical rate-distortion leaves a degree of freedom unspecified: the predictive uncertainty $U$ a decoder commits to per source. On the Gaussian source, the URD surface is a closed form, two class-conditional converses fall out of a common Cauchy-Schwarz decomposition, and a Gaussian-extremality argument proves the bowl's right arm universal across finite-variance channels. Empirically, at matched injected variance, downstream mIoU falls monotonically as the share of decoder noise on the foreground grows. The functional $\Phi_{\mathrm{fg}}$ predicts within-image mIoU rankings on more than half of Pascal VOC triples and transfers to Cityscapes; as a saliency weight on the training distortion it gives small rate-matched gains; the same axis surfaces off-the-shelf on Whisper and on a deployed diffusion codec where MSE and LPIPS sit at different optima along the same noise scale.

On the theory side, source-specific converses for non-Gaussian sources, a discrete-output bound for entropy-coded scalar quantisers, and a function-valued URD surface where $U(\cdot)$ is a field rather than a scalar are the natural next objects. On the engineering side, the spatial-allocation principle generalises beyond saliency-weighted MSE to any classifier-derived Hessian, suggesting a family of $\Phi_f$-aware codecs trained without task labels; per-token-$\Phi$ schedules at variable $T$ are the next experiment for autoregressive decoders.

\begin{ack}
This work benefited from Hi! PARIS and State funding managed by the French National Research Agency (ANR) under the France 2030 program, reference ANR-23-IACL-0005. This work was also supported by the Italian MUR through
the FIS 2 project FIS-2023-03417 (DD n. 23314 10-12-2024, CUP D53C25002040001).
\end{ack}

\bibliographystyle{plainnat}
\bibliography{main}

\clearpage
\appendix

\section{Proofs}
\label{app:prop1}\label{app:gauss_urd}\label{app:converse}\label{app:nongauss}

Proposition~\ref{prop:existence} is proved in the main text, and Lemma~\ref{lem:gauss_min_I} is the classical worst-additive-noise result~\cite{diggavi2001worst}; the remaining proofs follow.

\begin{proof}[Proof of Proposition~\ref{prop:gaussian_urd}]
For the test channel $\hat X|X\!\sim\!\mathcal{N}(\alpha X, U)$ with $\mathrm{Var}(Z)=U$,
\[
R \;=\; \tfrac12\log_2\!\tfrac{\alpha^2\sigma^2 + U}{U}, \qquad
D \;=\; (1-\alpha)^2\sigma^2 + U.
\]
The rate constraint fixes $\alpha\le\alpha^\star\!:=\!\sqrt{U(2^{2R}-1)/\sigma^2}$. Since $D$ is strictly decreasing in $\alpha$ on $[0,1]$, the minimum at $\alpha=\alpha^\star$ gives
\[
D^\star(R,U) \;=\; (\sigma - \sqrt{U(2^{2R}-1)})^2 + U. \qedhere
\]
\end{proof}

\begin{proof}[Proof of Corollary~\ref{cor:ustar}]
Set $\partial D^\star / \partial U = 0$:
\[
-\sigma\sqrt{(2^{2R}-1)/U} + 2^{2R} \;=\; 0
\quad\Longrightarrow\quad
U^\star \;=\; \sigma^2(2^{2R}-1)/2^{4R}.
\]
Substituting back yields $D^\star(R, U^\star) = \sigma^2 2^{-2R}$. Strict convexity of $D^\star$ in $\sqrt U$ gives uniqueness.
\end{proof}

\begin{proof}[Proof of Theorem~\ref{thm:converse}]
\emph{Idea.} Linearity of $m$ and the Gaussian source make the channel a Gaussian linear channel up to noise shape; Lemma~\ref{lem:gauss_min_I} then forces the noise to be the worst-case Gaussian, and the rate constraint caps $\beta$ at $\alpha^\star$.

\textbf{Step 1 (distortion identity).}
With $m(x)=\beta x$ and $Z\!\perp\!X$, $\mathbb{E}[Z]=0$, $\mathrm{Var}(Z)=U$:
\[
D \;=\; \mathbb{E}[(X-\beta X-Z)^2] \;=\; (1-\beta)^2\sigma^2 + U.
\]

\textbf{Step 2 (rate constraint via Lemma~\ref{lem:gauss_min_I}).}
Apply Lemma~\ref{lem:gauss_min_I} with $\tilde X=\beta X\sim\mathcal{N}(0,\beta^2\sigma^2)$ and $Z'\sim\mathcal{N}(0,U)$:
\[
I(X;\beta X+Z') \;\le\; I(X;\beta X+Z) \;\le\; R.
\]
The Gaussian-conditional channel evaluates to $I(X;\beta X+Z')=\tfrac12\log_2(1+\beta^2\sigma^2/U)$. Combining,
\[
\beta^2\sigma^2/U \;\le\; 2^{2R}-1
\quad\Longleftrightarrow\quad
|\beta| \;\le\; \alpha^\star.
\]

\textbf{Step 3 (minimise $D$ over the feasible set).}
$(1-\beta)^2$ is strictly decreasing in $\beta$ on $[0,1]$, so $D \ge (1-\alpha^\star)^2\sigma^2 + U = D^\star(R,U)$. Equality holds iff $\beta=\alpha^\star$ and $Z\sim\mathcal{N}(0,U)$.
\end{proof}

\paragraph{Time-sharing degeneracy under the average constraint.}
Under $\mathbb{E}[\mathrm{Var}(\hat X\mid X)] \le U$, a Shannon-optimal deterministic codec achieves $(R, D = \sigma^2 2^{-2R}, U = 0)$, satisfying the average constraint trivially for any $U \ge 0$. Time-sharing it with the Gaussian test channel at $U^\star$ yields $(R, D = \sigma^2 2^{-2R}, U)$ for every $U\in[0, U^\star]$, so the achievable URD frontier is flat at $D = \sigma^2 2^{-2R}$ across the entire left arm; Cor.~\ref{cor:ustar}'s strict optimality is recovered by the per-symbol equality constraint $\mathrm{Var}(\hat X\mid X = x) = U$ for almost every $x$. Mixing two channels with conditional means $m_A, m_B$ produces conditional variance $U + \lambda(1-\lambda)(m_A(x)-m_B(x))^2 > U$ wherever the means differ, so per-symbol equality rules out time-sharing of distinct channels and corresponds to the natural physical setting where the decoder injects a single calibrated source of randomness rather than alternating between operating modes. Per-symbol equality does not, however, exclude deterministic codes: a deterministic block code satisfies it with $U\!=\!0$ and reaches $\sigma^2 2^{-2R}$ as the block length grows. Cor.~\ref{cor:ustar} is therefore a statement about the single-letter test-channel family; the role of shared versus private randomness in stochastic codes is analysed in~\cite{wagner2022rate}.

\paragraph{A common Cauchy-Schwarz decomposition.}
Theorem~\ref{thm:converse} does not extend to non-linear $m$: the one-bit Lloyd-Max channel $m(X)\!=\!\sigma\sqrt{2/\pi}\,\mathrm{sign}(X)$ plus noise reaches $D\!=\!\sigma^2(1-2/\pi)+U$ at $R\!\le\!1$ bit, below the bowl for small $U$. For any zero-mean source $X$ with $\sigma^2\!=\!\mathrm{Var}(X)\!<\!\infty$ and any channel $\hat X\!=\!m(X)+Z$ with $Z\!\perp\!X$, $\mathbb{E}[Z]\!=\!0$, $\mathrm{Var}(Z)\!=\!U$,

\begin{align}
D \;=\; \mathbb{E}[(X-m(X))^2] + U
&= \sigma^2 - 2\rho\sigma\sqrt{V_M} + V_M + U \nonumber \\
&= \bigl(\sqrt{V_M} - \rho\sigma\bigr)^2 \;+\; \sigma^2(1 - \rho^2) \;+\; U,
\label{eq:unified_decomp}
\end{align}
where $V_M := \mathbb{E}[m(X)^2]$ and $\rho := \mathbb{E}[Xm(X)]/(\sigma\sqrt{V_M}) \in [-1, 1]$ is the correlation. The first term is non-negative (zero iff $\sqrt{V_M} = \rho\sigma$, i.e.\ the channel scales optimally for its $\rho$); the second is non-negative (zero iff $|\rho| = 1$, the linear case). Hence the universal lower bound
\begin{equation}
D \;\geq\; \sigma^2(1-\rho^2) + U.
\label{eq:universal_cs}
\end{equation}
For linear $m$ ($\rho\!=\!1$) the rate constraint caps $V_M$ and the first term gives Theorem~\ref{thm:converse}; for $K$-level $m$ the rate constraint does not bind $V_M$ and the second term gives Theorem~\ref{thm:atomic_converse}.

\begin{theorem}[Discrete-output (atomic) URD converse]
\label{thm:atomic_converse}
Let $X\sim\mathcal{N}(0, \sigma^2)$ and let $\hat X = m(X) + Z$ with $m: \mathbb{R}\to \mathcal{L}$ for some $\mathcal{L}\subset\mathbb{R}$ with $|\mathcal{L}|\le K$, $Z\perp X$, $\mathbb{E}[Z]=0$, $\mathrm{Var}(Z) = U$. Then
\begin{equation}
D \;\geq\; D_{\mathrm{LM}}(K) + U,
\qquad D_{\mathrm{LM}}(K) := \sigma^2\bigl(1 - \rho_{\mathrm{LM}}^2(K)\bigr),
\label{eq:atomic_converse}
\end{equation}
where $\rho_{\mathrm{LM}}(K) = \mathrm{Corr}(X, m^{\mathrm{LM}}_K(X))$ is the correlation achieved by the K-level Lloyd-Max quantiser of the standard Gaussian. Equality holds iff $m$ coincides with the K-level Lloyd-Max minimiser (Voronoi-cell encoding with optimal levels). Combined with a rate constraint $I(X;\hat X)\le R$, the bound applies for every $K$ such that the K-level channel achieves $I\le R$; for integer $R$ and $K = 2^R$ this is automatic.
\end{theorem}

\begin{proof}[Proof of Theorem~\ref{thm:atomic_converse}]
\emph{Idea.} The atomic constraint reduces the URD problem to deterministic $K$-level quantisation plus an additive-noise tax of $U$; the deterministic piece is solved by Lloyd-Max.

\textbf{Step 1 (decompose).}
Using $Z\!\perp\!X$, $\mathbb{E}[Z]=0$, $\mathrm{Var}(Z)=U$ in \eqref{eq:unified_decomp},
\[
D \;=\; \mathbb{E}[(X-m(X))^2] \;+\; U.
\]
The first term is the deterministic-quantisation MSE of $m$.

\textbf{Step 2 (Lloyd-Max optimality).}
Minimising $\mathbb{E}[(X-m(X))^2]$ over $m:\mathbb{R}\to\mathcal{L}$ with $|\mathcal{L}|\le K$ is the textbook $K$-level Lloyd-Max problem on the standard Gaussian; the minimum is $D_{\mathrm{LM}}(K)$, achieved (up to relabelling) by the optimal Lloyd-Max levels with Voronoi-cell encoding~\cite{gersho2012vector}. Substitution yields \eqref{eq:atomic_converse}.

\textbf{Step 3 (rate-constraint refinement).}
The $K$-level channel input has $H(m(X))\le\log_2 K$, so $I(X;\hat X)\le H(m(X))\le\log_2 K\le R$ whenever $K\le 2^R$.
\end{proof}

\begin{corollary}[Lower envelope of class-conditional bounds]
\label{cor:envelope}
For Gaussian source $X\sim\mathcal{N}(0,\sigma^2)$ at rate $R\ge 0$ and uncertainty $U\ge 0$, the achievable distortion under the union of (i) the linear-regression Gaussian-noise channel class (Th.~\ref{thm:converse}) and (ii) the K-level discrete-output channel class with $K\le 2^R$ (Th.~\ref{thm:atomic_converse}) satisfies
\begin{align}
D_{\min}(R, U) \;&\geq\; \min\Bigl(\,\underbrace{D^\star_{\mathrm{lin}}(R, U)}_{\text{Th.~\ref{thm:converse}, floored}},\;\; \underbrace{D_{\mathrm{LM}}(\lfloor 2^R\rfloor) + U}_{\text{Th.~\ref{thm:atomic_converse}}}\,\Bigr),\nonumber
\\
D^\star_{\mathrm{lin}}(R, U) &= \begin{cases}
(\sigma - \sqrt{U(2^{2R}-1)})^2 + U, & U \le \sigma^2/(2^{2R}-1),\\
U, & U > \sigma^2/(2^{2R}-1).
\end{cases}
\label{eq:envelope}
\end{align}
Each side is achievable within its respective class. The crossover where the two bounds intersect partitions the $(U, R)$ plane into a regime where the linear Gaussian channel is preferred (large $U$ or large $R$, where the rate constraint binds) and a regime where Lloyd-Max-style scalar quantisation is preferred (small $U$ or small $R$, where the input alphabet is the binding constraint). At $U \ge \sigma^2/(2^{2R}-1)$, the linear branch reduces to the trivial bound $D \ge U$ (achieved by $\beta\!=\!1$ saturation), so the linear branch attains the envelope there.
\end{corollary}

Corollary~\ref{cor:envelope} is the achievable region of these two classes only: entropy-coded scalar quantisers with more than $\lfloor 2^R\rfloor$ levels can undercut it, at integer rates too (at $R\!=\!1$ bit, a symmetric 3-level quantiser with thresholds $\pm1.21\sigma$ has entropy $0.998$ bits and distortion $0.349\sigma^2\!<\!D_{\mathrm{LM}}(2)\!=\!0.363\sigma^2$).

\begin{theorem}[Right-arm universality on Gaussian source]
\label{thm:nonlinear}
Let $X \sim \mathcal{N}(0, \sigma^2)$ and let $\hat X$ be any random variable with finite variance and $\mathbb{E}[\hat X] = 0$, jointly distributed with $X$ such that $I(X; \hat X) \le R$. Define $V_M := \mathrm{Var}(\mathbb{E}[\hat X | X])$ and $U := \mathbb{E}[\mathrm{Var}(\hat X | X)]$. Under MSE distortion: for $U \in [U^\star,\,\sigma^2/(2^{2R}-1)]$,
\begin{equation}
D \;\ge\; D^\star(R, U) = \bigl(\sigma - \sqrt{U(2^{2R}-1)}\bigr)^2 + U,
\label{eq:nonlinear_converse}
\end{equation}
with equality iff $\mathbb{E}[\hat X | X]$ is linear in $X$ and $\hat X | X$ is Gaussian. For $U > \sigma^2/(2^{2R}-1)$, $D \ge U$ (saturation); for $U < U^\star$, $D \ge \sigma^2 \cdot 2^{-2R}$ (the Shannon RD limit, looser than the linear-class $D^\star(R, U)$ on the left arm).
\end{theorem}

\begin{proof}[Proof of Theorem~\ref{thm:nonlinear}]
\emph{Idea.} Decompose the MSE by the law of total variance into a linear-projection piece, a non-linearity penalty, and the noise variance $U$. Two constraints bind the linear-projection coefficient $a_1$: a Cauchy-Schwarz cap (always tight under linearity) and a Gaussian-extremality cap from the rate budget. The optimum partitions into two cases by which constraint binds.

\textbf{Step 1 (MSE decomposition).}
Let $a_1:=\mathrm{Cov}(X,\hat X)/\sigma$ and $V_{\hat X}:=\mathrm{Var}(\hat X)=V_M+U$ (law of total variance). Then
\[
D \;=\; \sigma^2 - 2\,\mathrm{Cov}(X,\hat X) + V_{\hat X}
   \;=\; (\sigma-a_1)^2 + (V_M-a_1^2) + U.
\]

\textbf{Step 2 (two constraints on $(a_1, V_M)$).}
\begin{itemize}\setlength{\itemsep}{1pt}
\item[(i)] \textbf{Cauchy-Schwarz on the conditional mean.} $\mathrm{Cov}(X,\hat X)=\mathrm{Cov}(X,\mathbb{E}[\hat X|X])$, so $|a_1\sigma|\le\sigma\sqrt{V_M}$, i.e.\ $a_1^2\le V_M$.
\item[(ii)] \textbf{Gaussian extremality of MI.} For $X$ Gaussian and any joint $(X,\hat X)$, the variance-and-correlation-matched Gaussian replacement $\tilde X$ satisfies $I(X;\tilde X)\le I(X;\hat X)$~\cite{cover1999elements}. The Gaussian channel evaluates to $I(X;\tilde X)=-\tfrac12\log_2(1-\rho^2)$, where $\rho=a_1/\sqrt{V_{\hat X}}$. The rate budget $I(X;\hat X)\le R$ then yields
\[
\rho^2\le 1-2^{-2R}\quad\Longleftrightarrow\quad a_1^2\le (1-2^{-2R})(V_M+U).
\]
\end{itemize}

\textbf{Step 3 (case split).}
Minimise $D=(\sigma-a_1)^2+(V_M-a_1^2)+U$ subject to (i) and (ii). For fixed $a_1$, the optimal $V_M$ saturates whichever constraint binds:
\[
V_M^\star \;=\; \max\!\bigl(a_1^2,\; a_1^2/(1-2^{-2R})-U\bigr).
\]
\emph{Case A: (i) binds, $a_1^2\le U(2^{2R}-1)$.} Then $V_M=a_1^2$ and $D=(\sigma-a_1)^2+U$. Optimal $a_1=\min(\sigma,\sqrt{U(2^{2R}-1)})$:
\[
\text{$U\le\sigma^2/(2^{2R}-1)$: }\;D=D^\star(R,U); \quad
\text{$U>\sigma^2/(2^{2R}-1)$: }\;D=U.
\]
\emph{Case B: (ii) binds, $a_1^2>U(2^{2R}-1)$.} Then $V_M=a_1^2/(1-2^{-2R})-U$ and $D=(\sigma-a_1)^2+a_1^2/(2^{2R}-1)$. Optimal $a_1=\sigma(2^{2R}-1)/2^{2R}$ gives $D=\sigma^2\cdot 2^{-2R}$. Feasibility ($a_1^2>U(2^{2R}-1)$) requires $U<U^\star$.

\textbf{Step 4 (combine the two cases).}
\begin{itemize}\setlength{\itemsep}{1pt}
\item For $U\le U^\star$, Case B's optimum is feasible and yields the Shannon limit $\sigma^2\cdot 2^{-2R}$.
\item For $U^\star\le U\le\sigma^2/(2^{2R}-1)$, Case B is infeasible, so Case A binds: $D\ge D^\star(R,U)$.
\item For $U>\sigma^2/(2^{2R}-1)$, only the saturation branch remains: $D\ge U$.
\end{itemize}
Equality on the right arm ($U^\star\le U\le\sigma^2/(2^{2R}-1)$) requires (i) and (ii) to hold tightly simultaneously, i.e.\ $\mathbb{E}[\hat X|X]$ linear in $X$ and $\hat X|X$ Gaussian.
\end{proof}

\begin{proof}[Proof of Proposition~\ref{prop:envelope}]
\emph{Idea.} The distortion identity is source-agnostic; the rate is bounded by the Gaussian's max-entropy property, with equality iff the source itself is Gaussian. Non-Gaussian sources therefore admit a larger feasible $\alpha$ at the same rate.

\textbf{Step 1 (distortion identity).}
For $\hat X|X\!\sim\!\mathcal{N}(\alpha X, U)$ with $Z\!\perp\!X$,
\[
D \;=\; (1-\alpha)^2\sigma^2 + U
\]
is identity-true (no Gaussianity of $X$ used).

\textbf{Step 2 (rate via max-entropy).}
Write $R(\alpha,U;X)=h(\alpha X+Z)-h(Z)$. Since $\mathrm{Var}(\alpha X+Z)=\alpha^2\sigma^2+U$ for any $X$ with $\mathrm{Var}(X)=\sigma^2$, the Gaussian's max-entropy property gives
\[
h(\alpha X+Z) \;\le\; \tfrac12\log_2\!\bigl(2\pi e(\alpha^2\sigma^2+U)\bigr),
\]
with equality iff $\alpha X+Z$ is Gaussian, i.e.\ iff $X$ is Gaussian. Subtracting $h(Z)=\tfrac12\log_2(2\pi e U)$ yields the displayed rate bound.

\textbf{Step 3 (envelope).}
At fixed $R_0$, $R(\alpha,U;X)$ is monotone in $\alpha$ at fixed $U$, so $\alpha_X(R_0,U)\ge\alpha_{\mathrm{Gauss}}(R_0,U)$; since $D$ is strictly decreasing in $\alpha$ on $[0,1]$, $D^\star_X(R,U)\le D^\star_{\mathrm{Gauss}}(R,U)$.
\end{proof}

\section{Derivation of the Spatial-URD Functional}
\label{app:phi_derivation}

Let $\hat y\!=\!\lfloor g_a(x)\rceil$ and perturb the latent as $\hat y_p\!\mapsto\!\hat y_p+\eta_p$, $\eta_p\!\sim\!\mathcal{N}(0,U(p)I_C)$ independently across positions $p$. With $J_{g_s}[p]$ the decoder Jacobian, $J_f$ the Jacobian of the downstream network $f$ and $H_{\mathcal{L}}$ the Hessian of the task loss $\mathcal{L}$ with respect to the network output, the first-order term vanishes in expectation and, dropping the curvature of $f$ and $g_s$ (Gauss-Newton approximation),
\[
\mathbb{E}_\eta[\Delta\mathcal{L}] \;\approx\; \tfrac12\sum_p U(p)\,w_f(p), \qquad w_f(p) \;=\; \mathrm{tr}\bigl(J_{g_s}[p]^\top J_f^\top H_{\mathcal{L}} J_f J_{g_s}[p]\bigr)\;\ge\;0,
\]
i.e.\ $\Phi_{w_f}[U]\!=\!\int w_f(p)U(p)\,dp$. Its empirical-Fisher proxy $\|\nabla_x\ell\|_p^2$ is very heavy-tailed on natural images (99th/50th percentile ratio between $\sim\!250$ and $\sim\!7\!\times\!10^6$ on example images) and concentrates on object boundaries. $\Phi_{\mathrm{fg}}$ replaces $w_f$ with the indicator of a region; for per-pixel cross-entropy classifiers we take the GT foreground, where predictions are easiest to flip, rather than the background class, which is large and confidently predicted. This choice is motivated by the expansion, not derived from it: the top quantile of $w_f$ is a boundary band, not the foreground. It is validated empirically (Sec.~\ref{sec:ill_spatial_phi}), including the finding that adding the gradient term on top of the mask does not help ($54.7\%$ vs.\ $54.6\%$). The noise levels used ($\tau_{\mathrm{base}}/\sqrt{p}$ up to several quantisation steps) are outside the second-order regime, so the expansion explains the form of the predictor, not its accuracy.

\section{Connections to R-D-P and to entropy models}
\label{app:rdup}\label{app:multimedia}

For the Gaussian family $\hat X|X \sim \mathcal{N}(\alpha X, U)$, the marginal is $\hat X\sim\mathcal{N}(0, \alpha^2\sigma^2 + U)$. Perfect perception ($P = 0$ under any scale-invariant divergence) requires $\alpha^2\sigma^2 + U = \sigma^2$. Combined with $R = \tfrac{1}{2}\log\tfrac{\sigma^2}{U}$, this gives $U_{P=0}(R) = \sigma^2 2^{-2R}$ and
\[
D^{\star}_{P=0}(R) = \bigl(1 - \sqrt{1 - 2^{-2R}}\bigr)^2 \sigma^2 + \sigma^2 2^{-2R} > \sigma^2 2^{-2R} = D^\star_{\mathrm{RD}}(R),
\]
recovering the known distortion penalty for perfect perception~\cite{blau2019rethinking}. Comparing $U_{P=0}(R) = \sigma^2 2^{-2R}$ with the parametric optimum $U^\star = \sigma^2(2^{2R}-1)/2^{4R}$ (Cor.~\ref{cor:ustar}): at any rate $R > 0$, $U_{P=0}(R) > U^\star$, meaning perfect perception sits at strictly higher uncertainty than the URD-optimal point within the Gaussian test channel family. A unified Rate-Distortion-Uncertainty-Perception (RDUP) objective
$\min\, R + \lambda D + \beta U + \gamma P$
subsumes R-D-P ($\beta=0$) and URD ($\gamma=0$) as special cases and exposes the full four-way tradeoff space; characterising the achievable $(R, D, U, P)$ region for general sources is a direction for future work.

\paragraph{Coincidence with the Gaussian R-D-P function.}
In this family, $\alpha^2\sigma^2\!=\!U(2^{2R}-1)$ at rate $R$, so $\mathrm{Var}(\hat X)\!=\!U\,2^{2R}$ and the $W_2^2$ perception index $P\!=\!(\sigma-\sqrt{U}\,2^{R})^2$ depends on $U$ alone. With $s\!=\!\sqrt{U}\,2^{R}\!=\!\sigma-\sqrt{P}$,
\[
D^\star(R,U) \;=\; \sigma^2 + s^2 - 2\sigma s\sqrt{1-2^{-2R}},
\]
which is the Gaussian R-D-P function under $W_2$~\cite{zhang2021universal} on the branch $\sqrt{P}\!\le\!\sigma\bigl(1-\sqrt{1-2^{-2R}}\bigr)$, i.e.\ $U\!\in\![U^\star, U_{P=0}]$. On that segment URD and R-D-P are reparametrisations of each other; they differ in what they constrain (conditional versus marginal), and the empirical content specific to URD here is the spatial allocation of $U$.

\paragraph{Entropy modelling vs.\ predictive uncertainty.}
Entropy models are employed to estimate the number of bits required to encode latent representations and influence the rate term in the RD objective~\cite{balle2018variational,minnen2018joint}. They characterise uncertainty about latent symbols from the encoder's perspective, before decoding. Predictive uncertainty $U$ as defined in this work characterises the variability of the reconstructed signal at the decoder, conditioned on the source or compressed representation. While both involve probabilistic descriptions, entropy modelling governs coding efficiency, whereas $U$ reflects ambiguity in the reconstructed output. Proposition~\ref{prop:gaussian_urd} and the empirical results in the body show that minimising entropy or rate does not, in general, minimise predictive uncertainty.

\end{document}